\documentclass[conference]{IEEEtran}
\IEEEoverridecommandlockouts
\usepackage{caption}
\usepackage{cite}
\usepackage{amsmath,amssymb,amsfonts}
\usepackage{algorithmic}
\usepackage{graphicx}
\usepackage{textcomp}
\usepackage{xcolor}
\usepackage{booktabs}
\usepackage{url}
\usepackage{float}
\usepackage{multirow}
\usepackage{array}
\usepackage{microtype}  % Better word spacing in justified text
\def\BibTeX{{\rm B\kern-.05em{\sc i\kern-.025em b}\kern-.08em
    T\kern-.1667em\lower.7ex\hbox{E}\kern-.125emX}}

\begin{document}

\title{Interpretable Multimodal Depression Screening on Cam-CAN via fMRI Connectivity Graph Neural Networks and Clinical Measures}
\author{%
  \IEEEauthorblockN{Ruiheng Yu$^{\dagger}$, Martin Katzman$^{\ddagger,\S,\P,\|}$, Alexandria Greifenberger$^{\ddagger}$, Elssa Toumeh$^{\ddagger,\S}$,\\ 
  Sachinthya Lokuge$^{\ddagger,**}$, Tia Sternat$^{\ddagger,\S}$, Xinyu Qin$^{\dagger}$, and Lu Wang$^{\dagger,\dagger\dagger,*}$}

  \IEEEauthorblockA{$^{\dagger}$\textit{Department of Biomedical Engineering, University of Houston}, USA\\
  \texttt{\{ryu11, xqin5 \}@cougarnet.uh.edu, lwang71@central.uh.edu}}
  \IEEEauthorblockA{$^{\dagger\dagger}$\textit{Department of Health Systems \& Population Health Sciences, University of Houston}, USA}

  \IEEEauthorblockA{$^{\ddagger}$\textit{START Clinic for Mood and Anxiety Disorders}, Canada\\
  \texttt{\{mkatzman, agreifenberger, etoumeh, tsternat\}@startclinic.ca}}
  
  \IEEEauthorblockA{$^{\S}$\textit{Adler Graduate Professional School}, Canada \hfil
  $^{\P}$\textit{Department of Psychology, Lakehead University}, Canada} 
  \IEEEauthorblockA{$^{\|}$\textit{Northern Ontario School of Medicine}, Canada \hfil
  $^{**}$\textit{Department of Psychology, Virginia Tech}, USA \texttt{slokuge@vt.edu}}

  \thanks{$^{*}$Corresponding author: Lu Wang (lwang71@central.uh.edu).}%
}
\maketitle

% ========================================================================
% ABSTRACT
% ========================================================================

\begin{abstract}
Population-based screening for Major Depressive Disorder requires balancing sensitivity against specificity to avoid overwhelming clinical resources. Existing screening pipelines often rely on self-report questionnaires and do not integrate neuroimaging with clinical phenotypes. We evaluate multimodal decision-level fusion that combines resting-state fMRI connectivity graphs with clinical measures (sleep quality, anxiety, age) for depression screening. Using the Cam-CAN cohort (N=652; $\sim$15\% reporting depression requiring treatment), we compare graph neural network (GNN) architectures and fusion policies under 5-fold cross-validation with nested validation. A Graph Isomorphism Network with Risk-Union Fusion (RUF) achieves AUC of 0.85 with 62\% sensitivity at 90\% specificity, supporting sensitivity-oriented first-stage screening by flagging risk detected by either modality. Integrated Gradients identifies connectivity biomarkers localizing predominantly to temporal and cingulate regions. These results support interpretable multimodal integration for population-based depression screening.
\end{abstract}


% ========================================================================
% INTRODUCTION
% ========================================================================
\begin{figure*}[t]
\centering
\includegraphics[width=0.95\textwidth]{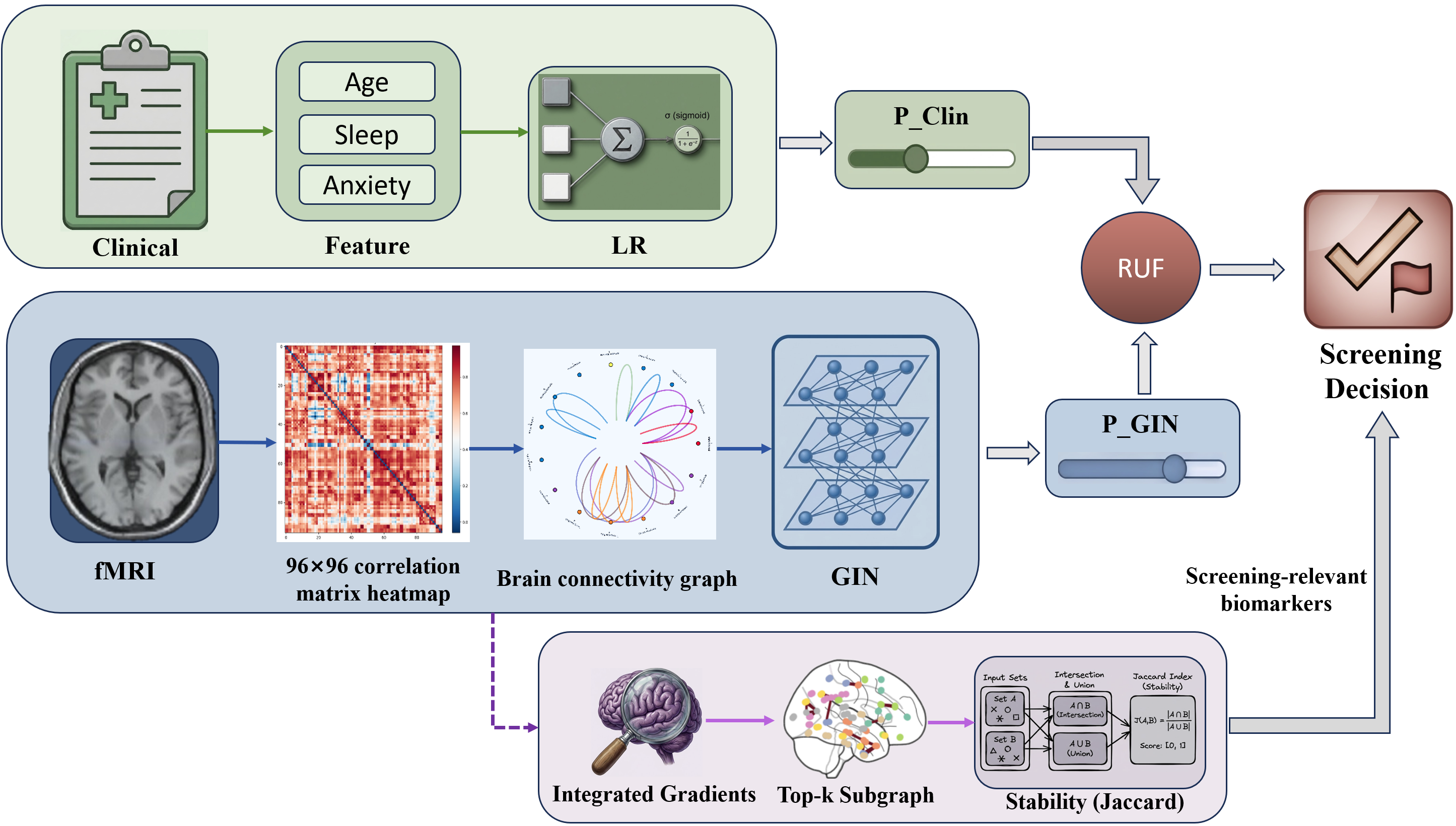}
\caption{Overview of the proposed interpretable multimodal depression screening framework. Resting-state fMRI connectivity graphs are modeled with a GIN to produce neuroimaging-based risk, while clinical variables are modeled separately; risks are combined via Risk-Union Fusion (RUF) for sensitivity-oriented screening, with Integrated Gradients-based subgraph analysis providing population-level interpretability and stability assessment.}
\label{fig:framework}
\end{figure*}
\section{Introduction}

Major Depressive Disorder (MDD) affects over 280 million people worldwide~\cite{world2017depression}, representing a leading cause of disability. Population-based depression screening must balance sensitivity to identify at-risk individuals with specificity to avoid overwhelming clinical resources. Current screening approaches rely primarily on subjective self-report questionnaires (e.g., Hospital Anxiety and Depression Scale (HADS), Patient Health Questionnaire-9 (PHQ-9)) vulnerable to response bias. Resting-state functional MRI (rs-fMRI) offers objective biomarkers by revealing altered connectivity in depression-related networks such as the Default Mode Network (DMN) and limbic structures~\cite{greicius2008resting,hamilton2011default}. Translating these findings into reliable screening tools requires addressing class imbalance in population cohorts ($<$20\% prevalence), providing interpretable biomarkers, and integrating neuroimaging with clinical context.

Unlike vectorized approaches that discard topological structure, graph neural networks (GNNs) preserve the relational inductive bias of brain connectivity, learning from both regional activations and inter-regional communication patterns~\cite{wu2020comprehensive,li2021braingnn}. Beyond foundational architectures such as BrainGNN~\cite{li2021braingnn}, BrainNetCNN~\cite{kawahara2017brainnetcnn}, and Transformer-based variants~\cite{kan2022brain}, depression-specific work has further advanced this direction: DepressionGraph~\cite{xia2023depressiongraph} uses a two-channel readout to mitigate pooling-induced information loss; BPI-GNN~\cite{zheng2024brainib} leverages prototype learning for interpretable MDD diagnosis; and Korhonen et al.~\cite{pitsik2023topology} examined how FC-graph topology shapes GNN classification of MDD. A recent systematic review~\cite{chan2025discovering} highlights that biomarker robustness across folds and attribution methods remains an open issue. Yet these methods typically operate on single-modality data, target clinically-defined MDD cohorts rather than population screening, and do not quantify prediction reliability or biomarker stability under realistic class imbalance, both of which are critical for clinical deployment.

Neuroimaging data alone provide incomplete information for depression screening. Clinically relevant phenotypes such as sleep disturbance (PSQI) and comorbid anxiety (HADS-A) are strong depression predictors~\cite{kessler2015anxious} yet rarely integrated into purely imaging-based models. Combining these modalities offers a more complete representation of an individual's clinical state~\cite{zhou2024multi}, paralleling broader advances in multimodal representation learning~\cite{li2025taco,li2025m}. The optimal integration strategy remains unclear: end-to-end joint training offers representational learning benefits but may be sensitive to modality imbalance, while decision-level fusion provides flexibility and robustness at the cost of potential information loss. In screening, where false negatives are costlier than false positives, a risk-union policy maximizes sensitivity by triggering follow-up when either modality indicates elevated risk.

To address these challenges, we evaluate multimodal decision fusion strategies combining GNN-encoded fMRI connectivity with clinical phenotypes on the Cambridge Centre for Ageing and Neuroscience (Cam-CAN) cohort~\cite{taylor2017cambridge}, validated for mental health research. Our contributions are: (1) \textit{Comprehensive evaluation of fusion strategies}: a comparison of end-to-end multimodal GNN variants against decision-level fusion policies (OR, AND, weighted averaging) under 5-fold cross-validation, showing that a simple GIN with RUF (union-of-risk / max-risk aggregation) achieves competitive screening performance (AUC=0.854$\pm$0.125, Sens=0.681$\pm$0.194, Spec=0.957$\pm$0.028); (2) \textit{Biomarker stability and interpretability}: cross-fold stability analysis of top-15 connectivity biomarkers (Jaccard$\approx$0.10) via Integrated Gradients, with consistent network-level localization to temporal and cingulate regions (40\% of edges)~\cite{cui2022interpretable}; and (3) \textit{Screening-optimized operating points}: extended metrics for class-imbalanced screening (PR-AUC=0.693$\pm$0.233, Bal-Acc=0.758$\pm$0.118, Sens@90\%Spec=0.620$\pm$0.242) to support clinical decision-making. Figure~\ref{fig:framework} illustrates the framework.

% ========================================================================
% METHODS
% ========================================================================

\section{Methods}

Our proposed framework (Figure \ref{fig:framework}) consists of three main components: (1) fMRI connectivity graph construction and GNN encoding, (2) clinical feature encoding, and (3) Risk-Union Fusion with Integrated Gradients-based interpretability analysis.

\subsection{Dataset and Participants}

We use the Cambridge Centre for Ageing and Neuroscience (Cam-CAN) dataset~\cite{taylor2017cambridge}, a large-scale community cohort. Unlike clinical samples with confirmed MDD diagnoses, Cam-CAN represents a realistic population screening context where the goal is to identify individuals with depression history from a general population. We selected participants with complete fMRI across all three paradigms (resting-state, movie-watching, sensorimotor) and valid Stage 1 mental-health assessments, yielding N=652 for resting-state analyses with $\sim$100 (15.3\%) reporting a history of depression requiring treatment. This class imbalance necessitates careful metric selection. Within positives, a substantial fraction also met HADS-A $\geq$ 8, consistent with depression-anxiety comorbidity~\cite{kessler2015anxious}, and a subset had PSQI $>$ 5; other psychiatric comorbidities (e.g., bipolar, substance use) are not consistently coded in Cam-CAN and are acknowledged as a limitation.

\textbf{Ground truth definition.} Positive cases were defined as participants with a documented history of \textit{clinician-diagnosed depression requiring treatment}, ascertained through the structured Cam-CAN Stage 1 home interview~\cite{taylor2017cambridge,shafto2014cambridge}. Only participants reporting a formal prior diagnosis \textit{and} corresponding treatment were labeled positive. We emphasize that this is \textit{not} a symptom-based self-report (e.g., HADS-D thresholding) but a recall of clinician-confirmed diagnosis and treatment history, closer in spirit to a structured clinical screen than a questionnaire instrument such as PHQ-9, which Cam-CAN does not administer. For label-quality validation, all positive cases concurrently met HADS-D $\geq$ 8 (100\% concordance). This strategy avoids circularity between the HADS-A clinical feature and the ground truth label, and reflects realistic population-screening conditions where gold-standard structured interviews (e.g., SCID) are typically unavailable.

\textbf{Clinical phenotypes.} We extracted a clinical feature vector $\mathbf{x}_{\text{clin}} \in \mathbb{R}^3$ to capture broader physiological and behavioral context: (1) \textit{HADS-A} (anxiety), selected due to high comorbidity between anxiety and depression affecting approximately 60\% of cases~\cite{kessler2015anxious}; (2) \textit{PSQI}~\cite{buysse1989pittsburgh}, since sleep disturbance is a core MDD diagnostic criterion; and (3) \textit{Age} to control for age-related changes in functional connectivity~\cite{spreng2020default}. Because ground truth uses treatment history rather than the HADS-D subscale, including HADS-A as a feature does not introduce circularity.

\subsection{fMRI Preprocessing and Graph Construction}

\textbf{Preprocessing.} Raw fMRI data underwent standard preprocessing including slice-timing correction, motion correction via rigid-body realignment, spatial normalization to Montreal Neurological Institute 152 template space, and temporal bandpass filtering (0.01 to 0.1 Hz) to isolate low-frequency fluctuations characteristic of resting-state connectivity. To mitigate motion-related artifacts, framewise displacement (FD) was computed per subject following Power et al.~\cite{power2014methods}; subjects with mean FD $>$ 0.5 mm or with $>$ 20\% high-motion volumes (FD $>$ 0.5 mm) were excluded. Six rigid-body motion parameters together with their first derivatives and mean white-matter and cerebrospinal-fluid signals were regressed out as nuisance covariates prior to bandpass filtering. The reported N=652 reflects subjects retained after these quality-control criteria.

\textbf{Brain parcellation.} We employed the Harvard-Oxford cortical and subcortical probabilistic atlas to parcellate the brain into 96 bilateral ROIs (48 cortical per hemisphere + 16 subcortical structures), ensuring reproducible ROI definitions and clinically interpretable anatomical labels for identified biomarkers.

\textbf{Graph construction.} For each subject, we construct a brain connectivity graph $G = (\mathcal{V}, \mathcal{E}, \mathbf{A}, \mathbf{X})$ where: (1) Nodes $\mathcal{V}$ correspond to the 96 ROIs; (2) Edges $\mathcal{E}$ define functional connections between regions; (3) The adjacency matrix $\mathbf{A} \in \mathbb{R}^{96 \times 96}$ encodes connection strengths derived from Pearson correlation coefficients between ROI time series; (4) The node feature matrix $\mathbf{X} \in \mathbb{R}^{96 \times 96}$ where each row $\mathbf{x}_i = \mathbf{A}_{i,:}$ represents the \textit{connectivity profile} of region $i$, i.e., its functional connectivity to all other regions. This captures both local (node degree) and global (network participation) properties. To reduce noise and retain only statistically meaningful connections, we apply correlation-based thresholding: $A_{ij} = r_{ij}$ if $|r_{ij}| > \tau_{\text{graph}}$, and $A_{ij} = 0$ otherwise. We searched $\tau_{\text{graph}} \in \{0.1, 0.2, 0.3, 0.4, 0.5\}$ via grid search and selected $\tau_{\text{graph}} = 0.3$ using a held-out validation subset \textit{within each training fold} based on validation AUC, balancing graph sparsity with information retention and ensuring no data leakage. This strategy is consistent with standard benchmarking protocols~\cite{cui2022braingb}.

\subsection{Model Architectures}

\textbf{Graph neural network encoder.} We employ a Graph Isomorphism Network (GIN)~\cite{xu2018powerful} as our primary fMRI connectivity encoder due to its provable expressiveness and strong empirical performance on graph classification tasks. The architecture consists of five GIN convolutional layers with hidden dimension 128. Each layer applies the transformation:
\begin{equation}
\mathbf{h}_v^{(l+1)} = \text{MLP}^{(l)}\left( (1 + \epsilon^{(l)}) \cdot \mathbf{h}_v^{(l)} + \sum_{u \in \mathcal{N}(v)} \mathbf{h}_u^{(l)} \right)
\end{equation}
where $\mathbf{h}_v^{(l)}$ is the feature representation of node $v$ at layer $l$, $\mathcal{N}(v)$ denotes neighbors of $v$, $\epsilon^{(l)}$ is a learnable parameter controlling self-loop importance, and $\text{MLP}^{(l)}$ is a two-layer multilayer perceptron with ReLU activation. The final graph-level embedding $\mathbf{h}_{\text{graph}} \in \mathbb{R}^{128}$ is obtained via global sum pooling across all nodes. This embedding is passed to a linear classifier to produce the GNN prediction probability $P_{\text{GNN}} \in [0,1]$.

\textit{Choice of GIN and limitations.} GIN was selected for its provable Weisfeiler-Lehman-equivalent expressiveness on graph-classification tasks~\cite{xu2018powerful} and for its prior validation on rs-fMRI analyses~\cite{kim2020understanding}. We note two known limitations: (i) like other message-passing GNNs, deeply stacked GIN layers are susceptible to over-smoothing~\cite{chen2020measuring}, which we mitigate by limiting depth to five layers and applying dropout (rate = 0.5); and (ii) the MLP update in GIN treats edge weights only implicitly through neighborhood aggregation, which can underweight fine-grained connectivity-strength information. Other recent directions in graph learning, such as fairness-aware and unlearning-capable GNNs~\cite{chen2025frog}, are beyond the scope of this work but are relevant for future clinical deployment. To assess sensitivity to architecture choice, we compared GIN against a Graph Convolutional Network (GCN)~\cite{kipf2016semi} baseline with matched depth, hidden dimension, and training protocol; GCN yielded AUC = \textbf{0.782$\pm$0.171}, Sens@90\%Spec = \textbf{0.523$\pm$0.285} (vs. GIN: 0.812$\pm$0.186 and 0.580$\pm$0.353, respectively), supporting the choice of GIN as the primary encoder while indicating that the overall framework is not strongly architecture-dependent.

\textbf{Clinical feature encoder.} The clinical feature vector $\mathbf{x}_{\text{clin}} = [\text{Age}, \text{PSQI}, \text{HADS-A}]$ is processed by a logistic regression model to produce $P_{\text{clin}} \in [0,1]$; features are z-scored within each training fold. A two-layer MLP encoder (3$\to$64$\to$2) yielded comparable performance, so the simpler logistic regression model was retained to minimize overfitting given the low input dimensionality.

\subsection{Multimodal Fusion Strategies}

We compare two categories of multimodal integration, focusing on decision-level integration, which is often preferable in screening applications due to robustness to modality imbalance and interpretability.

\textbf{End-to-end joint training.} The GNN encoder and clinical encoder are jointly trained with feature-level concatenation: $[\mathbf{h}_{\text{graph}}; \mathbf{h}_{\text{clin}}] \in \mathbb{R}^{160}$, followed by a shared classifier. The entire model is trained end-to-end with a single cross-entropy loss weighted to address class imbalance (positive class weight = 5.49). We evaluated several architectural variants including Bayesian edge uncertainty quantification and expert constraint mechanisms, though these did not improve performance over the simple joint model.

\textbf{Decision-level fusion.} GNN and clinical models are trained \textit{independently}, each producing a prediction probability. At inference, predictions are combined via fusion rules:
\begin{itemize}
    \item \textbf{Risk-Union Fusion (RUF)}: $\hat{y} = \mathbb{I}[P_{\text{GNN}} \geq t] \lor \mathbb{I}[P_{\text{clin}} \geq t]$, predicting positive if \textit{either} modality predicts positive. Final probability: $P_{\text{RUF}} = \max(P_{\text{GNN}}, P_{\text{clin}})$.
    \item \textbf{AND Fusion}: $\hat{y} = \mathbb{I}[P_{\text{GNN}} \geq t] \land \mathbb{I}[P_{\text{clin}} \geq t]$, predicting positive only if \textit{both} modalities agree.
    \item \textbf{Soft Fusion}: $P_{\text{soft}} = 0.5 \cdot P_{\text{GNN}} + 0.5 \cdot P_{\text{clin}}$, equal-weight averaging.
    \item \textbf{Weighted Fusion}: $P_{\text{weighted}} = 0.7 \cdot P_{\text{GNN}} + 0.3 \cdot P_{\text{clin}}$, GNN-biased averaging (weights selected via validation).
\end{itemize}

The threshold $t$ is selected to match the desired operating point (e.g., 90\% specificity) within the training fold via nested validation. RUF is suited to first-stage screening where false negatives carry higher cost, while AND fusion serves as a confirmatory rule that minimizes false positives at the cost of reduced sensitivity.

\subsection{Training Procedures}

All models were implemented using PyTorch and PyTorch Geometric. Training used the Adam optimizer with learning rate $\eta = 0.001$, trained for up to 50 epochs with early stopping (patience = 15 epochs based on validation loss). Class imbalance was addressed via inverse frequency weighting: positive class weight = 5.49, negative class weight = 1.0. Dropout (rate = 0.5) was applied to GNN layers for regularization. All hyperparameter choices (learning rate, dropout, $\tau_{\text{graph}}$, fusion weights, decision thresholds) were determined using a 20\% validation subset \textit{nested within each training fold}, ensuring that hyperparameter selection and threshold tuning do not leak information from the test set.

% ========================================================================
% EXPERIMENTAL SETUP
% ========================================================================

\section{Experimental Setup and Evaluation Metrics}

\textbf{Cross-validation.} We employed 5-fold stratified cross-validation (80\% train with nested 20\% validation for hyperparameter tuning, 20\% test). Stratification preserves the $\sim$15\% positive rate per fold, providing robust estimates of generalization performance. All reported results are mean$\pm$SD across the 5 test folds.

\textbf{Evaluation metrics.} Given the class imbalance ($\sim$15\% positive) typical of population screening, we prioritize metrics robust to class skew and clinically interpretable: \textbf{AUC-ROC} and \textbf{PR-AUC} (the latter more informative under imbalance, as it focuses on the minority class); \textbf{Balanced Accuracy} = (Sens + Spec)/2; sensitivity and specificity at the default threshold $t=0.5$; and \textbf{Sensitivity at 90\% Specificity}, a clinically relevant operating point. We deliberately de-emphasize raw accuracy, since a trivial all-negative classifier would achieve 85\%.

\textbf{Statistical testing.} To assess consistency of performance differences across folds, we conduct paired comparisons using both the paired $t$-test and the non-parametric Wilcoxon signed-rank test, reporting two-tailed $p$-values, interpreted cautiously given the limited sample size ($n=5$ folds).

% [CONTINUED IN NEXT MESSAGE DUE TO LENGTH...]

% ========================================================================
% SECTION: RESULTS  
% ========================================================================

\section{Results}

\subsection{Multimodal Fusion Performance}
\begin{figure}[t]
\centering
\includegraphics[width=0.82\linewidth]{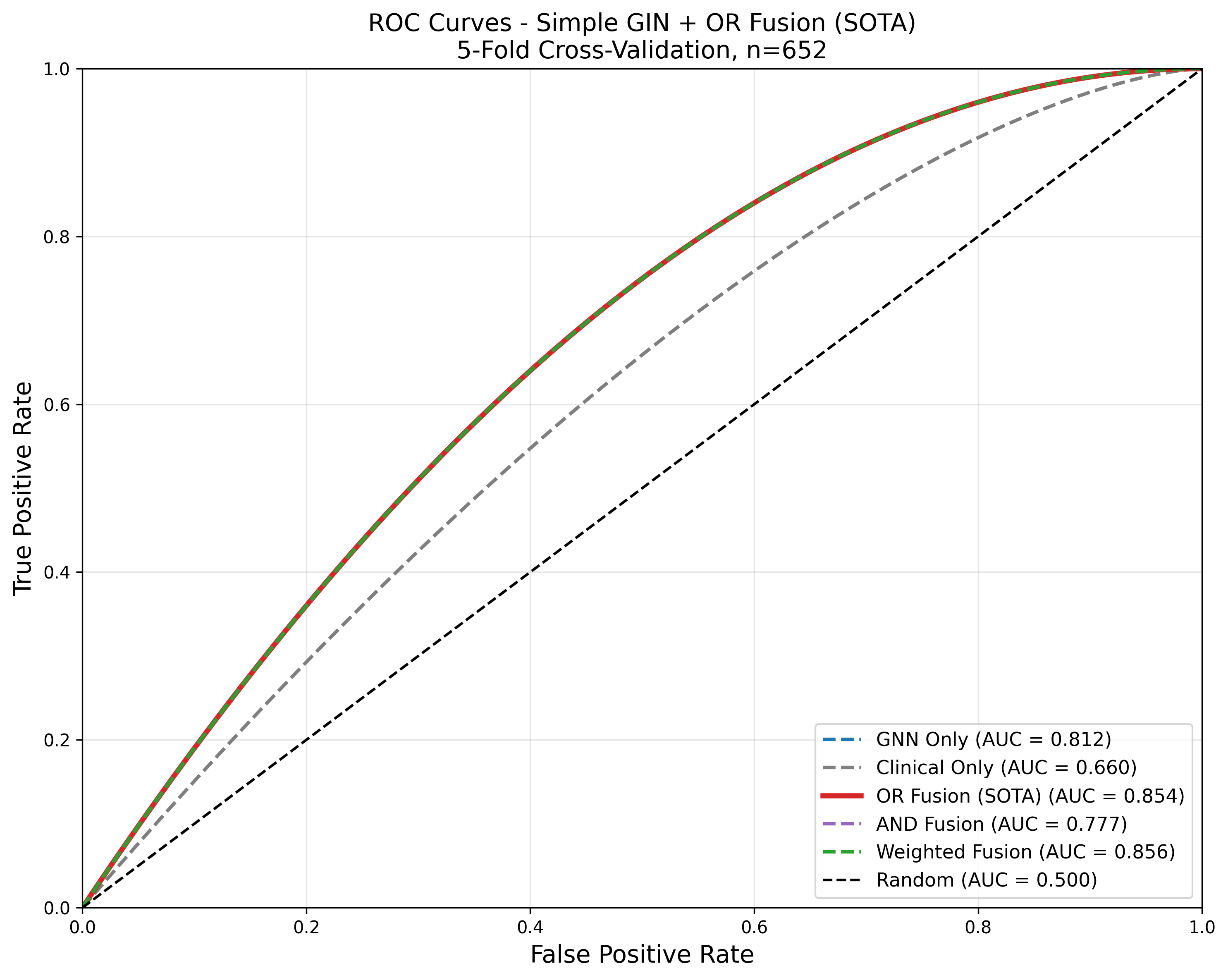}
\caption{ROC Curves for Multimodal Fusion Strategies. RUF achieves AUC=0.854±0.125, outperforming GNN-only (0.812±0.186) and clinical-only (0.659±0.076).}
\label{fig:roc_curves}
\end{figure}

Table \ref{tab:main_results} presents the primary comparison of multimodal fusion strategies against single-modality baselines on resting-state fMRI data.

\begin{table*}[htbp]
\caption{Main Results: Performance of Multimodal Fusion Strategies (Resting-State fMRI, 5-Fold cross-validation). Parentheses show 95\% bootstrap CIs for AUC and Sens@90\%Spec. Unless otherwise noted, 'Sens' and 'Spec' are computed at the default decision threshold t=0.5 (not fixed at 90\% specificity). AND fusion is intentionally conservative (confirmatory rule), yielding ~100\% specificity with near-zero sensitivity at t=0.5.}
\begin{center}
\small
\begin{tabular}{l c c c c c c}
\toprule
\textbf{Method} & \textbf{AUC} & \textbf{PR-AUC} & \textbf{Bal-Acc} & \textbf{Sens@90\%Spec} & \textbf{Sens} & \textbf{Spec} \\
\midrule
GNN Only & 0.812±0.186 (0.650-0.975) & 0.628±0.318 & 0.713±0.169 & 0.580±0.353 (0.250-0.950) & 0.450±0.361 & 0.976±0.029 \\
Clinical Only & 0.659±0.076 (0.575-0.750) & 0.376±0.055 & 0.555±0.054 & 0.300±0.095 (0.200-0.400) & 0.130±0.117 & 0.980±0.013 \\
\midrule
\textbf{RUF} & \textbf{0.854±0.125 (0.741-0.960)} & \textbf{0.693±0.233} & \textbf{0.758±0.118} & \textbf{0.620±0.242 (0.350-0.850)} & \textbf{0.681±0.194} & 0.957±0.028 \\
AND Fusion & 0.777±0.128 (0.640-0.910) & 0.453±0.189 & 0.510±0.012 & 0.040±0.055 (0.000-0.100) & 0.020±0.024 & \textbf{1.000±0.000} \\
Soft Fusion & 0.855±0.128 (0.720-0.980) & 0.551±0.241 & 0.664±0.128 & 0.520±0.285 (0.200-0.800) & 0.330±0.258 & 0.998±0.004 \\
Weighted Fusion & 0.856±0.128 (0.725-0.985) & 0.583±0.256 & 0.693±0.153 & 0.550±0.310 (0.250-0.850) & 0.390±0.306 & 0.996±0.007 \\
\bottomrule
\end{tabular}
\label{tab:main_results}
\end{center}
\end{table*}

RUF achieves AUC = 0.854$\pm$0.125, a gain of +0.042 over GNN-only and +0.195 over clinical-only. At 90\% specificity, RUF attains sensitivity = 0.620$\pm$0.242, detecting 62\% of positive cases at a 10\% false positive rate, yielding a 2.3:1 ratio of true positives to false positives favorable for two-stage screening. RUF is chosen as the primary screening policy, while AND fusion serves as a confirmatory rule. Figure~\ref{fig:roc_curves} shows the ROC curves for all fusion strategies.

\subsection{Ablation: Clinical Feature Contribution}

Excluding HADS-A from the clinical features reduces performance from AUC 0.853$\pm$0.127 to 0.822$\pm$0.139 and Sens@90\%Spec from 0.681$\pm$0.194 to 0.500$\pm$0.303, while specificity slightly increases (0.960$\pm$0.031$\to$0.967$\pm$0.029). This limited degradation suggests multimodal gains are primarily driven by graph-based connectivity features rather than coupling within the HADS subscales.

\subsection{Comparison with Traditional Baselines}

To demonstrate the advantage of graph-based representations over vectorized approaches, we compare against traditional ML baselines using the upper-triangle of the FC (functional connectivity) matrix as a 4560-dimensional feature vector (Table \ref{tab:baselines}).

\begin{table}[htbp]
\caption{Comparison with Vectorized FC Baselines. FC(vec) denotes vectorized functional connectivity features (upper-triangular entries). LR-L2: logistic regression with L2 regularization; SVM-RBF: support vector machine with radial basis function kernel; LGBM: Light Gradient Boosting Machine (LightGBM). Sens/Spec are computed at the default threshold $t=0.5$.}

\begin{center}
\small
\begin{tabular}{l c c c}
\toprule
\textbf{Method} & \textbf{AUC} & \textbf{Sens} & \textbf{Spec} \\
\midrule
FC + LR-L2 & 0.529±0.063 & 0.230±0.103 & 0.768±0.016 \\
FC + SVM-RBF & 0.444±0.079 & 0.090±0.020 & 0.913±0.022 \\
FC + LGBM & 0.521±0.053 & 0.070±0.040 & 0.915±0.023 \\
\midrule
GIN (Ours) & 0.812±0.186 & 0.450±0.361 & 0.976±0.029 \\
\textbf{GIN + RUF} & \textbf{0.854±0.125} & \textbf{0.681±0.194} & 0.957±0.028 \\
\bottomrule
\end{tabular}
\label{tab:baselines}
\end{center}
\end{table}

Our GNN-based approach outperforms traditional ML on vectorized FC features with an absolute AUC gain of +0.283 over the best baseline (0.529$\to$0.812), demonstrating the value of graph-structured representations. Vectorization discards network topology and yields unstable decision boundaries under class imbalance.

\subsection{Fusion Threshold Analysis}

RUF provides flexible sensitivity-specificity trade-offs via threshold $t$: we recommend $t=0.5$ for conservative screening (Sens=0.681, Spec=0.957; FPR=4.3\%). At the 90\%-specificity operating point (FPR=10\%), sensitivity reaches 0.620. Lowering $t$ further (e.g., 0.3) increases sensitivity at the cost of specificity. All reported results use the conservative $t=0.5$ operating point.

\subsection{fMRI Paradigm Comparison}

REST provides the most reliable screening signal in Cam-CAN; task paradigms may require paradigm-specific preprocessing/threshold tuning.

\begin{table}[htbp]
\caption{RUF Performance by fMRI Paradigm.}
\begin{center}
\begin{tabular}{l c c c}
\toprule
\textbf{Paradigm} & \textbf{AUC} & \textbf{Sensitivity} & \textbf{Specificity} \\
\midrule
\textbf{REST} & \textbf{0.854±0.125} & \textbf{0.681±0.194} & \textbf{0.957±0.028} \\
MOVIE & 0.701±0.038 & 0.150±0.084 & 0.920±0.072 \\
SMT & 0.697±0.044 & 0.400±0.261 & 0.644±0.066 \\
\bottomrule
\end{tabular}
\label{tab:paradigm_comparison}
\end{center}
\end{table}

% ========================================================================
% SECTION: INTERPRETABILITY
% ========================================================================

\section{Interpretability and Biomarker Analysis}

\textbf{Biomarker stability.} To quantify the consistency of identified biomarkers across cross-validation folds, we compute Jaccard similarity indices for the top-k edges selected in each fold:
\begin{equation}
J(E_i, E_j) = \frac{|E_i \cap E_j|}{|E_i \cup E_j|}
\end{equation}

\textbf{Attribution Method}: Edge importance is computed using Integrated Gradients (IG) ~\cite{sundararajan2017axiomatic}, a principled model-based attribution method. IG computes attributions with respect to the adjacency matrix $\mathbf{A}$ (edge weights). For each subject's graph with adjacency $\mathbf{A}$, IG computes:
\begin{equation}
IG_{ij}(\mathbf{A}) = (A_{ij} - A'_{ij}) \times \int_{\alpha=0}^{1} \frac{\partial F(\mathbf{A}' + \alpha(\mathbf{A}-\mathbf{A}'))}{\partial A_{ij}} d\alpha
\end{equation}
where $\mathbf{A}'$ is a zero baseline (no connectivity), and $F$ is the GIN classifier output probability. This quantifies how much each edge weight contributes to the depression prediction.

\textbf{Aggregation Protocol}: We compute IG per subject and then average absolute attributions across all subjects within each training fold: $\bar{I}_{ij} = \frac{1}{N_{\text{train}}} \sum_n |IG_{ij}^{(n)}|$. The top-$k$ edges are selected from this aggregated fold-level attribution map: $E_k = \text{Top-}k(\bar{I})$. Absolute IG captures importance magnitude; sign-specific analysis is left for future work.

\textbf{Leakage-Safe Protocol}: We report two stability measures to ensure no test-set leakage. \textit{Train-derived biomarkers}: top-$k$ edges selected from aggregated attributions on the training split, defining the biomarker set used for interpretation. \textit{Test-derived stability}: top-$k$ edges independently selected on the held-out test split using the same fold-trained model, used \textit{only} for stability evaluation. No hyperparameter selection or biomarker discovery is performed on test data.

For $k=15$, Integrated Gradients yields \textbf{training-derived stability} (pairwise Jaccard across training-selected biomarker sets) = 0.107$\pm$0.098 and \textbf{test-derived stability} = 0.103$\pm$0.099. We set $k=15$ for interpretability clarity and consistency with prior connectome biomarker reporting. The moderate Jaccard indicates that different GIN models focus on overlapping but not identical edge sets, reflecting inherent variability in learned representations across folds. Importantly, training and test stability are comparable, suggesting consistent generalization without overfitting to fold-specific patterns.

\textbf{Network-level localization.} Table~\ref{tab:network_distribution} shows the distribution of top-15 biomarker edges across canonical brain-network pairs.

\begin{table}[htbp]
\caption{Network Distribution of Top-15 Biomarkers (Integrated Gradients).}
\begin{center}
\begin{tabular}{l c c}
\toprule
\textbf{Network Pair} & \textbf{\# Edges} & \textbf{\%} \\
\midrule
Temporal-Temporal & 3 & 20.0\% \\
Cingulate-Cingulate & 3 & 20.0\% \\
Occipital-Occipital & 2 & 13.3\% \\
Frontal-Temporal & 2 & 13.3\% \\
Cingulate-Occipital & 2 & 13.3\% \\
Other & 3 & 20.0\% \\
\bottomrule
\end{tabular}
\label{tab:network_distribution}
\end{center}
\end{table}

\begin{figure}[H]
\centering
\includegraphics[width=1\linewidth]{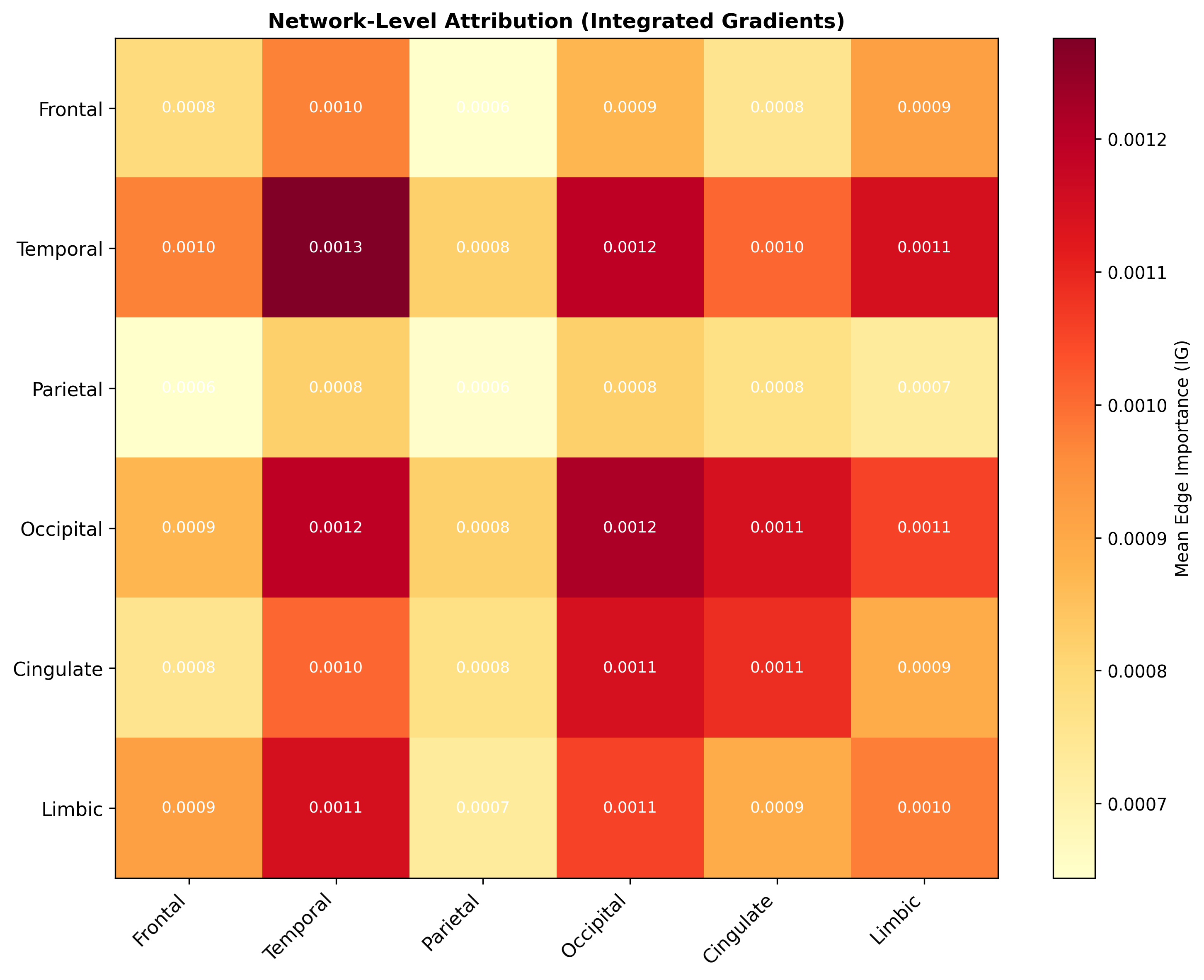}
\caption{Network-Level Attribution Heatmap (Integrated Gradients). Cell color intensity represents mean IG attribution. Temporal and cingulate connections account for 40\% of top-15 biomarkers.}
\label{fig:network_heatmap}
\end{figure}

\begin{figure}[H]
\centering
\includegraphics[width=0.95\linewidth]{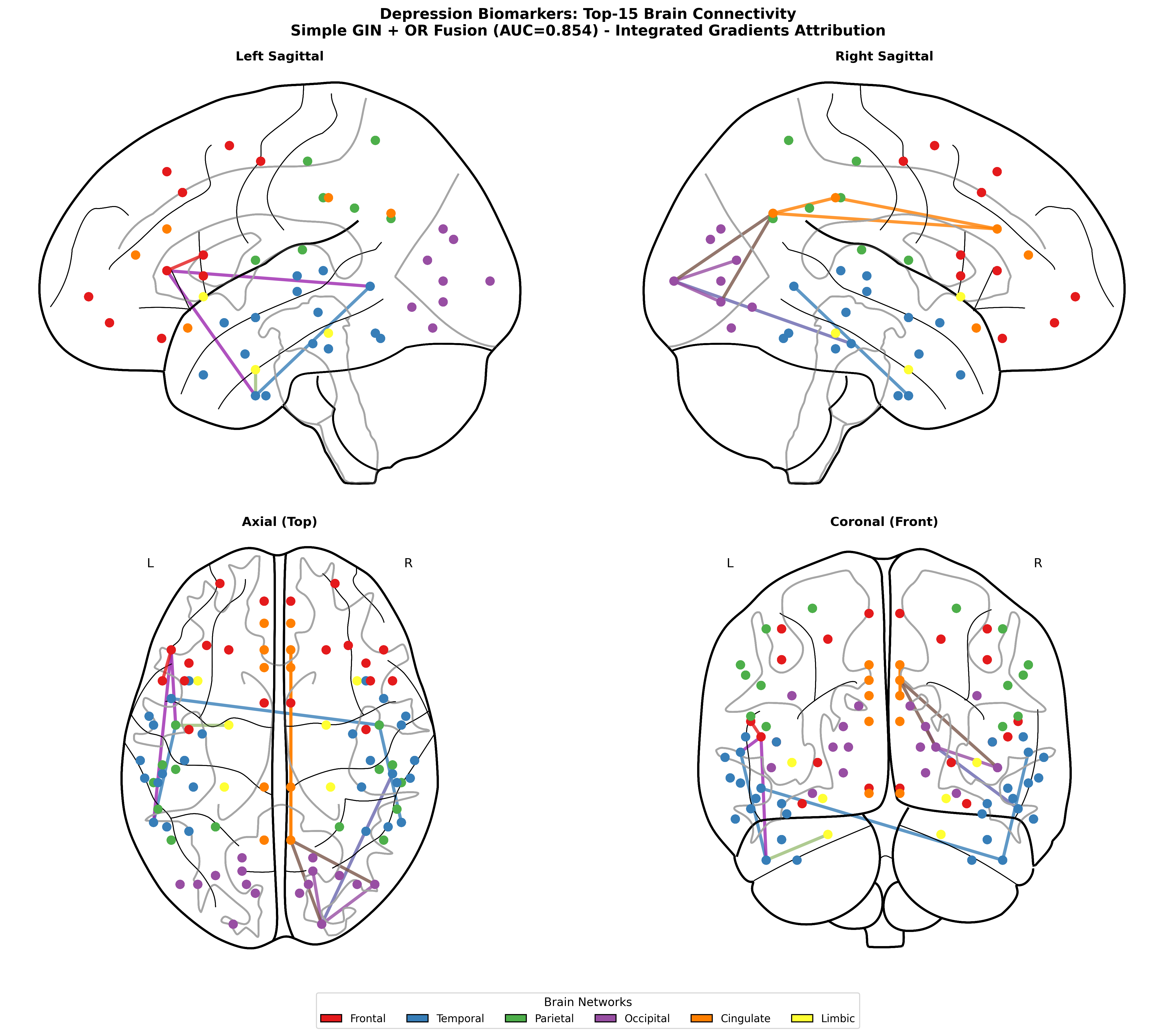}
\caption{Top-15 Connectivity Biomarkers identified by Integrated Gradients attribution. Key connections involve frontal-temporal, cingulate, and limbic regions.}
\label{fig:brain_biomarkers}
\end{figure}

The dominant localization to \textbf{temporal and cingulate regions} (40\% of edges combined) aligns with prior literature implicating these areas in depression. The cingulate gyrus contributes to emotion processing, motivation, and attention-behavior linking; its parietal portion is a core DMN component engaged during rest, self-reflection, and internally-directed cognition~\cite{hamilton2011default}. Cingulate-temporal connections are further linked to memory and emotional-processing deficits in depression. Figures~\ref{fig:network_heatmap} and~\ref{fig:brain_biomarkers} visualize the network-level attribution pattern and the top-15 biomarker edges on brain renderings.

\textbf{Feature importance validation.} To validate the model-relevance of the identified biomarkers, we performed a post-hoc masking experiment. Masking the top-15 identified edges in the test set resulted in a substantial performance drop: AUC decreased from 0.854 to 0.781 (absolute drop = 0.073, consistent across folds, n=5), whereas masking random edges yielded an AUC of 0.842 (drop = 0.012), supporting the relevance of identified biomarkers. Masking was applied only at inference time on the held-out test graphs.

% ========================================================================
% DISCUSSION & CONCLUSION
% ========================================================================

\section{Discussion}

RUF achieves competitive screening performance (AUC=0.854$\pm$0.125, Sens=0.681$\pm$0.194, Spec=0.957$\pm$0.028), with simple GIN+RUF outperforming complex end-to-end variants. This AUC is competitive with recent single-modality MDD-screening GNNs on comparable rs-fMRI cohorts~\cite{xia2023depressiongraph,pitsik2023topology}, while our decision-level multimodal fusion additionally provides the operating-point flexibility required for population screening. Integrated Gradients yields moderately stable biomarkers (Jaccard$\approx$0.10) localized primarily to temporal and cingulate connections, with additional frontal-temporal and limbic links.

\textbf{Clinical decision framework.} The fusion strategies naturally map to a two-stage clinical workflow: \textit{RUF} serves as a first-stage screening rule that maximizes detection (Sens=68\%) by flagging individuals positive if \textit{either} neuroimaging or clinical indicators suggest risk; \textit{AND fusion} serves as a confirmatory rule (Spec$\approx$100\%) that predicts positive only when \textit{both} modalities agree, minimizing false positives. The choice between them should be driven by downstream clinical capacity and the relative costs of missed cases versus unnecessary referrals.

\textbf{Paradigm-specific considerations.} Performance differences across fMRI paradigms (Table~\ref{tab:paradigm_comparison}) reflect distinct neural engagements. Resting-state (AUC=0.854) captures intrinsic dynamics without task demands, enabling reliable estimation of trait-like connectivity associated with depression vulnerability. Movie-watching (AUC=0.701) engages multiple cognitive systems and may obscure baseline abnormalities. Sensorimotor task (AUC=0.697) engages externally-directed processing that suppresses DMN activity, making it less sensitive to depression-related default-mode and limbic changes. For clinical screening, resting-state is preferred due to passive acquisition and higher AUC; task-specific preprocessing may be needed for task fMRI, and future work could explore multi-paradigm fusion.

\textbf{Limitations and future work.} Several limitations should be acknowledged. (1) \textit{Ground truth derivation:} Although our labels reflect clinician-diagnosed depression requiring treatment rather than symptom self-report, ascertainment relies on participant recall and may miss untreated or include remitted cases; prospective validation against SCID or PHQ-9 is needed. (2) \textit{Single-site cohort:} Cam-CAN is a single-site UK cohort skewed toward older adults; external validation on cohorts such as REST-meta-MDD is a priority. (3) \textit{Comorbidity:} Detailed psychiatric comorbidities beyond anxiety and sleep are not consistently coded in Cam-CAN. (4) \textit{Biomarker stability:} Jaccard$\approx$0.10 reflects inherent variability of attribution methods on a small number of folds; ensembling may yield more reproducible biomarkers. (5) \textit{Operating-point selection:} Threshold tuning currently requires fold-wise nested validation; calibrated probability outputs (e.g., Platt or temperature scaling) would enable transferable thresholds and a more automated screening pipeline.

\section{Conclusion}

A simple Graph Isomorphism Network combined with Risk-Union Fusion achieves AUC=0.854$\pm$0.125 for identifying individuals with clinician-diagnosed depression requiring treatment in the Cam-CAN cohort. Using treatment history as ground truth provides stronger clinical validity than questionnaire thresholds and avoids circularity with HADS-A features. Integrated Gradients reveals moderate biomarker stability (Jaccard$\approx$0.10) with localization to temporal and cingulate regions. These findings support interpretable multimodal screening tools for population studies, though external validation is needed before clinical deployment.

% ========================================================================
% REFERENCES
% ========================================================================
\bibliographystyle{IEEEtran}
\renewcommand{\IEEEbibitemsep}{0pt plus .5pt}
{\footnotesize\bibliography{refs}}

\end{document}